# Learning Generalist CT Representations through Heterogeneous Multi-Model Distillation

Praveenbalaji Rajendran[1], Mingzhe Hu[2], Shansong Wang[3], Keyur D. Shah[1], Hania Al-Hallaq[1], Zhen Tian[3], Chih-Wei Chang[1], Jun Zhou[1] and Xiaofeng Yang[1,2,3*]

[1]Department of Radiation Oncology and Winship Cancer Institute, Emory University, Atlanta, GA 30322
[2]Department of Computer Science and Informatics, Emory University, Atlanta, GA 30322
[3]Department of Radiation and Cellular Oncology, The University of Chicago, IL 60637

*Email: xfyang@uchicago.edu

## ABSTRACT

In medical imaging, foundation models (FMs) have emerged as powerful backbones for a wide range of downstream tasks. However, existing FMs are constrained by fixed input resolutions, fragmented task-specific knowledge, and the need for large-scale training corpora and substantial computational resources. To address these limitations, we propose multi-teacher consolidation through self-supervised agglomerative distillation for computed tomography (MOSAIC), a resolution-flexible multi-teacher self-supervised distillation framework for CT representation learning that consolidates complementary knowledge from diverse medical imaging FMs. Specifically, MOSAIC integrates feature-level distillation from multiple expert teachers with an image-based joint-embedding predictive architecture (I-JEPA) objective, enabling the model to learn robust anatomical, semantic, and contextual representations from multi-resolution computed tomography (CT) slices by predicting masked target features. We evaluated MOSAIC across various clinically relevant validation benchmarks spanning visual question answering (VQA), classification, segmentation, image registration, and survival prediction. Across these tasks, MOSAIC consistently outperformed or matched its teachers, demonstrating the effectiveness of consolidating complementary FMs into a unified, resolution-flexible CT representation model utilizing ~ 1.5M 2D CT slices rather than massive-scale pretraining.

## 1. INTRODUCTION

Computed tomography (CT) is one of the most widely used imaging modalities in modern medicine. In clinical practice, CT imaging is integral to the diagnosis, monitoring, and prognosis of numerous anatomical and pathological conditions [1, 2]. In recent years, the increasing availability of CT data has accelerated the development of deep learning (DL) based approaches in medical image analysis, including disease classification, organ and lesion segmentation, image registration, visual question answering (VQA), and survival prediction [3-5]. Despite these advances, many CT-based artificial intelligence (AI) approaches remain task-specific, requiring distinct architectures, training datasets, and optimizing strategies. However, clinical CT interpretation inherently requires reasoning across multiple representational levels from anatomical structure and spatial correspondence to pathological findings, limiting scalability and deployment of generalizable AI models in clinical workflows.

Foundation models (FMs) offer a promising alternative to task-specific approaches by amortizing representation learning across multiple downstream tasks [6, 7]. In medical imaging, FMs have demonstrated strong performance by leveraging large-scale supervised, self-supervised, and vision-language pretraining [8, 9]. Segmentation-oriented FMs such as MedSAM and SAM-Med3D enable promptable, generalizable medical image segmentation by learning dense spatial and boundary-aware representations. In parallel, vision-language FMs such as BiomedCLIP [10], CT-CLIP [11], Merlin [12], and RadFM [13] align visual representations with biomedical text, enabling semantic reasoning, report understanding, cross-modal retrieval, and VQA. Complementarily, self-supervised CT and radiology FMs, including CT-FM [14], SPECTRE [15], and Curia [16], demonstrate that large-scale image pretraining can learn anatomy-centric and pathology-relevant representations for classification, segmentation, image registration, and retrieval. However, these off-the-shelf FMs encode complementary but fragmented knowledge shaped by their distinct pretraining objectives, data sources, input resolutions, and feature spaces; therefore, no single FM sufficiently captures the full range of competencies required for CT interpretation.

As consolidating these complementary strengths remains a core challenge, knowledge distillation (KD) [17, 18] provides a natural mechanism for transferring knowledge from pretrained teacher models into compact student models. However, conventional KD approaches are often limited to single-teacher-single-student formulations or static ensemble strategies [19, 20], restricting their ability to exploit the complementary expertise distributed across multiple FMs. Multi-teacher KD (MKD) offers a more flexible alternative by training a single student to align with multiple teachers individually, enabling heterogeneous knowledge consolidation without requiring a shared architecture or common latent space. In computer vision, MKD has ushered in a new paradigm of agglomerative representation learning, where heterogeneous FMs trained with different objectives are distilled into a unified backbone. Representative approaches such as AM-RADIO [19] distill multiple vision FMs into a single backbone, while subsequent studies improve agglomerative distillation by addressing challenges such as resolution shifts, teacher imbalance, and loss balancing [21, 22]. Theia [20] further extends agglomerative distillation to robot learning by distilling diverse vision FMs into a compact backbone for downstream control. However, despite the proliferation of FMs in medical imaging, agglomerative representation learning remains comparatively underexplored, especially in CT imaging. Notably, existing biomedical MKD approaches, such as MMKD-CLIP, are often restricted to fixed input resolutions and relatively homogeneous teacher families, making them ill-suited to CT imaging, where downstream tasks span varying input resolutions, spatial scales, and anatomical contexts.

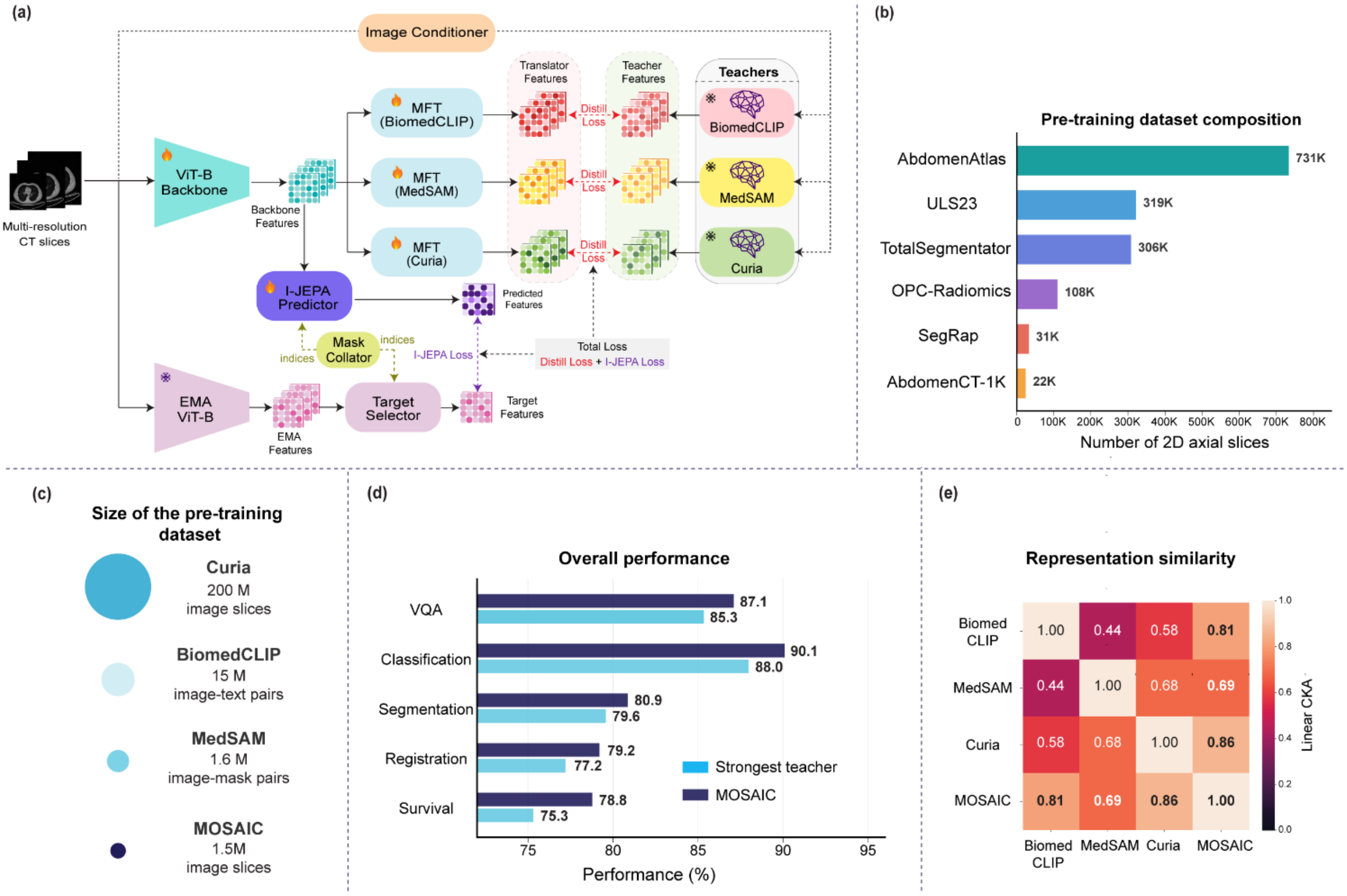

**Figure 1. MOSAIC pretraining framework, dataset composition, and representation-space analysis**. **a,** Overview of the MOSAIC multi-teacher distillation framework. Multi-resolution CT slices are encoded by a ViT-B student backbone, and aligned to frozen BiomedCLIP, MedSAM, and Curia teacher feature maps through teacher-specific feature translators, while an I-JEPA branch provides a self-supervised predictive objective on CT data. **b,** Composition of the MOSAIC pretraining corpus, comprising ~1.5M 2D axial CT slices curated from six public datasets. c, relative scale of the teacher pretraining corpora. **d,** Aggregate task-group performance of MOSAIC and the strongest teacher across VQA, classification, segmentation, registration, and survival prediction. **d,** Centered kernel alignment (CKA) representation-similarity matrix comparing MOSAIC with the three teacher encoders

To address these limitations, we propose multi-teacher consolidation through self-supervised agglomerative distillation for CT(MOSAIC), a resolution-flexible, multi-teacher self-supervised distillation framework that consolidates complementary knowledge from heterogeneous FMs into a unified Vision Transformer (ViT)-based CT encoder [25] (Fig. 1a). Specifically, MOSAIC distills semantic knowledge from vision-language FM (BiomedCLIP), boundary-aware spatial knowledge from segmentation FM (MedSAM), and anatomical knowledge from self-supervised radiology FM (Curia) through teacher-specific feature translators, enabling the student to integrate these heterogeneous representations within a single backbone. MOSAIC further combines multi-teacher feature distillation with an image-based joint embedding predictive architecture (I-JEPA) [26] objective computed directly on CT data, encouraging the student to learn data-grounded, contextual representations in addition to teacher-derived knowledge. To accommodate varying input resolutions, MOSAIC utilizes runtime positional-embedding interpolation in the student backbone with resolution-flexible feature translators that resample student features to match the target feature maps of teachers. Pretrained using ~1.5M 2D CT slices curated from six public datasets (Fig. 1b), a smaller pretraining corpus relative to its teachers (Fig. 1c). MOSAIC was evaluated across five downstream task groups: VQA, classification, segmentation, registration, and survival prediction. Across these tasks, MOSAIC consistently matched or exceeded the performance of its teachers (Fig. 1d). Furthermore, MOSAIC retained substantial alignment with all three teacher feature spaces (Fig. 1e), suggesting that heterogeneous FM distillation suggesting that heterogeneous FM distillation, coupled with target-domain self-supervised predictive learning, can integrate anatomical, semantic, disease-relevant CT representations within a single transferable encoder.

# 2. RESULTS

## 2.1 Representation analysis

We first analyzed the frozen CT representation space learned by MOSAIC and compared it with the representations produced by its teacher models. For each encoder, we extracted image-level embeddings from the DeepLesion-derived tumor localization benchmark and projected them into two dimensions using UMAP, [27]with samples annotated by their anatomical site. To quantify anatomical clustering in the embedding space, we computed leave-one-out 1-nearest-neighbor (1-NN) accuracy using the lesion-site labels (Fig. 2a). MOSAIC achieved the highest 1-NN accuracy (0.797), exceeding Curia (0.785), MedSAM (0.764), and BiomedCLIP (0.741). This indicates that MOSAIC embeddings provide stronger local anatomical organization than the individual teacher representations. Furthermore, MOSAIC provides more coherent anatomy-specific neighborhoods, suggesting that the distilled encoder captures both lesion-level anatomical context and broader CT representation structure.

We further quantified representational similarity between MOSAIC and its teachers using centered kernel alignment (CKA) [28, 29], which measures similarity between feature spaces. The CKA similarity matrix demonstrates that MOSAIC retained substantial similarity to all three teacher representations, with the highest alignment to Curia (CKA = 0.86), followed by BiomedCLIP (CKA = 0.81) and MedSAM (CKA = 0.68). In contrast, the pairwise similarities among the teacher models were lower, indicating that the teachers encode distinct and complementary representational structures. This non-uniform but multi-teacher similarity pattern suggests that MOSAIC does not simply reproduce a single teacher representation but instead consolidates complementary teacher-specific features into a unified CT embedding space (Fig. 1e).

## 2.2 Visual Question Answering

VQA assesses the fine-grained visual reasoning and semantic understanding capability of MOSAIC. We evaluated MOSAIC across two established VQA benchmarks, SLAKE-CT [30] and RadImageNet-CT [31]. The VQA tasks were categorized into closed-form questions, including fixed-vocabulary responses, and open-ended questions requiring free-text answers. Accuracy was reported separately for each question category and benchmark, with quantitative results summarized in Fig. 2c.

As shown in Fig. 2b-d, MOSAIC outperformed BiomedCLIP across both benchmarks and both question categories. On SLAKE-CT dataset, MOSAIC achieved a closed-form accuracy of 87.9% (95% confidence interval [CI], 82.8-91.6%) and an open-ended accuracy of 84.9% (95% CI, 80.0-88.7%), in comparison with 83.6% (95% CI, 78.1-88.0%) and 82.9% (95% CI, 77.9-87.0%) for BiomedCLIP. On RadImageNet-CT, MOSAIC achieved a closed-form accuracy of 91.3% (95% CI, 90.0-92.4%) and an open-ended accuracy of 79.6% (95% CI, 76.7-82.1%), in comparison with 91.0% (95% CI, 89.7-92.1%) and 78.5% (95% CI, 75.6-81.1%) for BiomedCLIP. Qualitative visualizations in Fig. 2b and Fig. 2c further demonstrate that MOSAIC provides more accurate answers than BiomedCLIP across representative RadImageNet-CT and SLAKE-CT questions. These results indicate that MOSAIC encodes robust CT-domain representations that support fine-grained anatomical and pathology-level reasoning across both closed-form and open-ended VQA tasks.

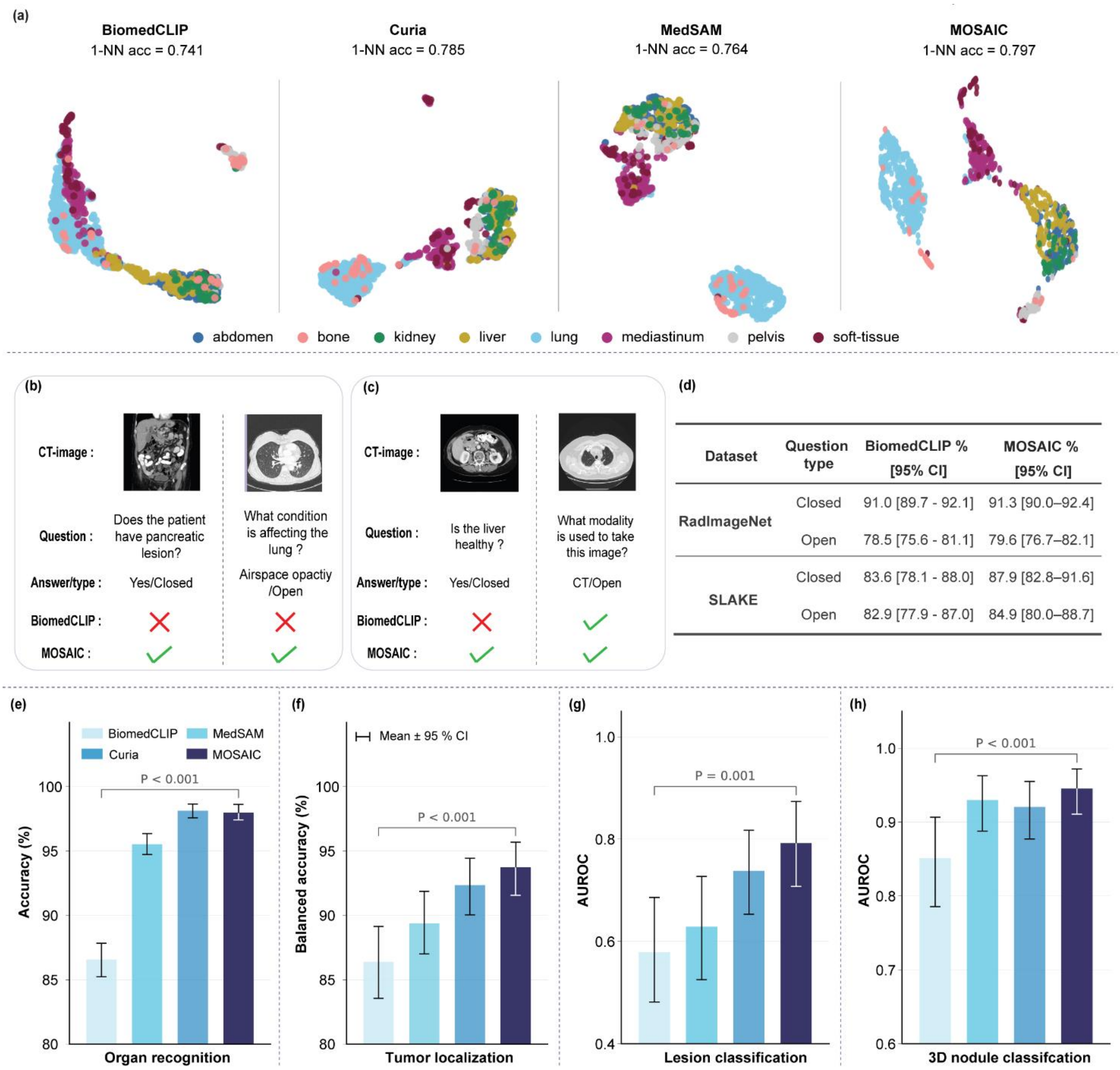

(d)

| Dataset | Question type | BiomedCLIP % [95% CI] | MOSAIC % [95% CI] |
| --- | --- | --- | --- |
| RadImageNet | Closed | 91.0 [89.7 - 92.1] | 91.3 [90.0–92.4] |
| | Open | 78.5 [75.6 - 81.1] | 79.6 [76.7–82.1] |
| SLAKE | Closed | 83.6 [78.1 - 88.0] | 87.9 [82.8–91.6] |
| | Open | 82.9 [77.9 - 87.0] | 84.9 [80.0–88.7] |

**Figure 2. MOSAIC representation analysis and performance on VQA and CT classification. a,** UMAP [27] projections of frozen image-level embeddings extracted from the DeepLesion-derived tumor localization benchmark [32], colored by their anatomical lesion site along with leave-one-out 1-nearest-neighbor (1-NN) accuracy. **b-c**, Representative visual question answering examples from RadImageNet-CT and SLAKE-CT, comparing answers generated using BiomedCLIP and MOSAIC. **d,** Closed-form VQA and open-ended VQA accuracy on RadImageNet-CT and SLAKE-CT with 95% CI. **e-h,** Classification performance across four CT benchmarks: CT organ recognition, tumor localization, renal lesion classification, and 3D pulmonary nodule classification. Bars show mean classification performance with 95% CI.

## 2.3 Classification

Classification assesses the ability of distilled MOSAIC representations to discriminate clinically relevant categories. We evaluated MOSAIC on CT classification tasks spanning anatomical recognition, lesion localization, lesion characterization, and 3D pulmonary nodule classification. The following sections summarize performance across these task categories.

### 2.3.1 CT organ recognition

CT Organ Recognition evaluates whether MOSAIC encodes fine-grained anatomical representations by requiring the encoder to assign heterogeneous CT slices to their corresponding organ labels. To assess this capability across broad anatomical coverage, we used the Anatomy-CT benchmark from CuriaBench [16], derived from the TotalSegmentator [33] dataset Anatomy-CT benchmark comprises 54 organ labels spanning head, neck, thorax, abdomen, and pelvis. The quantitative results comparing MOSAIC with BiomedCLIP, MedSAM, and Curia, are provided in Supplementary Table S1. Despite the breadth of this 54-class whole-body benchmark, MOSAIC achieved accuracy of 98.0% (95% CI, 97.4-98.5%), comparable to Curia at 98.1% (95% CI, 97.6-98.7%), while surpassing MedSAM at 95.5% (95% CI, 94.7-96.4%) and BiomedCLIP at 86.6% (95% CI, 85.2-87.8%). The results (Fig. 2e) indicate that MOSAIC preserves Curia-like anatomical discrimination despite using a CT corpus more than two orders of magnitude smaller than the proprietary corpus used to pretrain Curia.

### 2.3.2 Tumor localization

Tumor localization evaluates MOSAIC’s ability to assign a lesion to its anatomical site on CT, a lesion-level classification task that depends jointly on lesion appearance and surrounding anatomical context. We evaluated this capability using the tumor localization benchmark [16], derived from the DeepLesion dataset [32], which comprises 2D CT images with lesion bounding boxes labeled across eight anatomical regions. Quantitative results comparing MOSAIC with the three teacher FMs are provided in Supplementary Table S2. On this lesion level localization task (Fig. 2f), MOSAIC achieved the highest balanced accuracy across all encoders at 93.2% (95% CI, 90.9-95.2%), outperforming Curia at 92.4% (95% CI, 90.0-94.4%), MedSAM at 89.4% (95% CI, 87.0-91.9%), and BiomedCLIP at 86.4% (95% CI, 83.6-89.1%), suggesting that multi-teacher distillation integrates complementary anatomical context and lesion-level cues into the CT encoder, thereby improving performance on lesion-site localization.

### 2.3.3 Renal-lesion classification

Discriminating solid renal tumors from renal cysts on CT is clinically important for treatment decision making and probes the encoder's capacity to capture fine-grained lesion-level representations of the renal parenchyma. To evaluate this capability, we used the Kidney Lesion Malignancy benchmark from CuriaBench [16], which is derived from the KiTS23 dataset [34] and it formulates the task as a class-balanced binary classification problem distinguishing solid renal tumors from renal cysts. Table S3 summarizes the quantitative evaluation of MOSAIC and its teachers on this benchmark, reporting AUROC with 95% CI. MOSAIC achieved the highest AUROC at 0.771 (95% CI, 0.685-0.84), compared with Curia at 0.738 (95% CI, 0.653-0.817), MedSAM at 0.629 (95% CI, 0.525-0.727), and BiomedCLIP at 0.579 (95% CI, 0.482-0.686). The quantitative comparison in Fig. 2g and the resolution analysis in supplementary Fig. S1a, further demonstrate that MOSAIC achieves strongest performance among all the encoders.

### 2.3.4 3D pulmonary nodule classification

We evaluated MOSAIC on 3D pulmonary nodule classification using the LUNA16 benchmark [35] from CuriaBench [16], a clinically relevant task that requires discriminating pulmonary nodules from volumetric CT context. Supplementary Table S4 summarizes the quantitative evaluation of MOSAIC and its teachers on this benchmark, reporting AUROC with 95% CI. MOSAIC achieved the highest AUROC 0.963 (95% CI, 0.936-0.983), outperforming MedSAM at 0.949 (95% CI, 0.914-0.975), Curia at 0.926 (95% CI, 0.885-0.959), and BiomedCLIP at 0.825 (95% CI, 0.752-0.881) (Fig. 2h and Supplementary Fig. S1b). The improvement was statistically significant ($P < 0.001$), indicating that MOSAIC representations remain effective when transferred from 2D slice-level encoding to 3D lesion-level classification. Moreover, it suggests that multi-teacher distillation enables MOSAIC to capture pulmonary nodule features that are informative for volumetric CT classification.

## 2.4 Segmentation

Segmentation evaluates the quality of FM representations to generate voxel-level predictions of clinically relevant anatomical structures and pathological targets. To assess MOSAIC across the spectrum of CT segmentation targets, we benchmarked it on three CT segmentation settings: multi-organ abdominal segmentation, gross tumor volume (GTV) delineation for lung cancer, and organs-at-risk (OAR) delineation for pancreatic-cancer radiotherapy treatment planning.

### 2.4.1 Multi-organ abdominal segmentation

Multi-organ abdominal segmentation evaluates the ability of MOSAIC to support dense anatomical delineation across diverse abdominal structures. We evaluated MOSAIC on the AMOS22 benchmark [36]. MOSAIC achieved the best overall performance, with a mean DSC of $0.920 \pm 0.040$ (95% CI, $0.919 \pm 0.922$) and an HD95 of $2.1 \pm 1.1$ mm (95% CI, 2.0-2.1 mm), outperforming both Curia (DSC: $0.912 \pm 0.047$; HD95: $2.4 \pm 1.4$ mm) and MedSAM (DSC: $0.903 \pm 0.052$; HD95: $2.6 \pm 1.7$ mm). Per-organ DSC and HD95 values are reported in Supplementary Table S5.

Qualitative results for the eight major abdominal organs are demonstrated in Fig. 3a, with the corresponding DSC summary shown in Fig. 3b. The segmentation masks generated from MOSAIC features align more closely with the ground-truth annotations than those generated from the strongest teacher, Curia, particularly for anatomically variable organs with relatively weak contrast boundaries, including the pancreas, stomach, and gallbladder. These improvements are consistent with the quantitative per-organ results, where MOSAIC achieved higher DSC values for the pancreas (0.874), stomach (0.931), and aorta (0.953) than both teacher encoders (Supplementary Table S5). Overall, these results suggest that multi-teacher distillation enables MOSAIC to integrate complementary anatomical context from Curia with boundary-aware spatial cues from MedSAM.

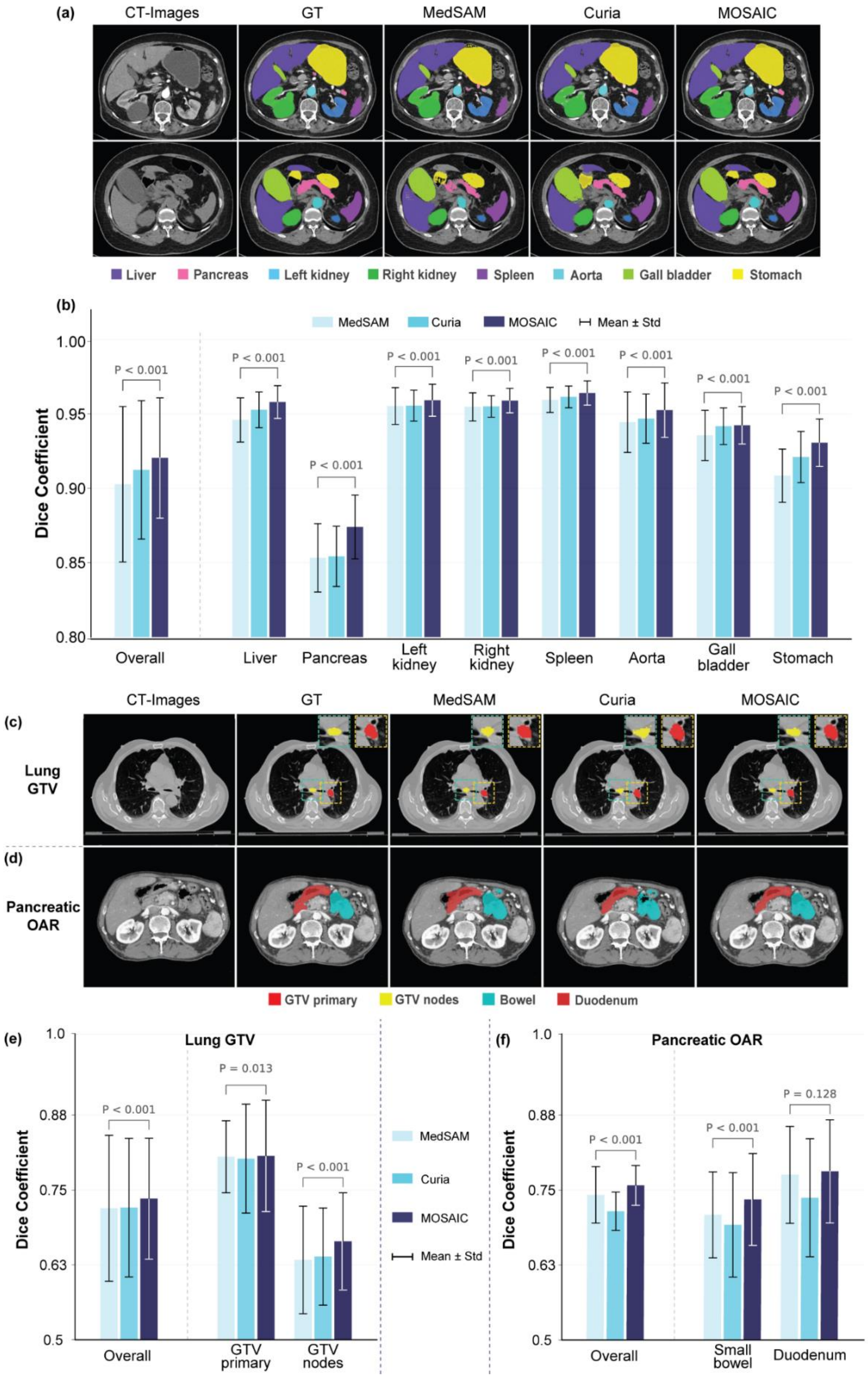

**Figure 3. MOSAIC improves dense CT segmentation across abdominal organs, lung GTV, and pancreatic OAR. a,** Representative AMOS22 abdominal CT slices demonstrating CT images, ground-truth masks, and predictions from MedSAM, Curia, and MOSAIC across eight major abdominal organs. **b,** Overall and per-organ DSC for multi-organ abdominal segmentation, reported as mean ± standard deviation. **c,** Representative lung GTV segmentation results including GTV-primary and GTV-nodal delineations. **d,** Representative pancreatic OAR segmentation results for small bowel and stomach/duodenum. **e,** Quantitative DSC comparison for lung GTV segmentation, including overall, GTV-primary, and GTV-nodal performance, reported as mean ± standard deviation. **f,** Quantitative DSC comparison for pancreatic OAR segmentation, including overall, small bowel, and stomach/duodenum performance, reported as mean ± standard deviation.

### 2.4.2 Gross tumor volume segmentation

In radiation oncology, GTV delineation is indispensable to treatment planning as the contour directly defines the dose-prescription target. Thus, to assess lesion-level segmentation in radiotherapy, we evaluated MOSAIC on the NSCLC GTV benchmark [37], which includes both primary tumor segmentation and mediastinal lymph nodes.

Across these targets, MOSAIC exhibited its largest representational gain on the nodal subtask, achieving a DSC of 0.664 ± 0.081 and outperforming both Curia (0.639 ± 0.081) and MedSAM (0.633 ± 0.090). In contrast, on GTV-primary segmentation, the student and teacher encoders achieved similar performance, with DSC values of 0.807 ± 0.093 for MOSAIC, 0.805 ± 0.060 for MedSAM, and 0.802 ± 0.091 for Curia. On aggregate DSC, MOSAIC reached 0.735 ± 0.101, exceeding Curia (0.720 ± 0.116) and MedSAM (0.719 ± 0.122). MOSAIC also achieved the lowest aggregate HD95 of 4.2± 0.6 mm, compared with 4.8 ± 0.9 mm for Curia and 4.3 ± 0.7 mm for MedSAM, indicating improved boundary alignment. Per-class DSC and HD95 values are summarized in Supplementary Table S6. As shown in Fig. 3c, MOSAIC provides improved nodal segmentation, with contours closely overlapping the radiologist annotations. The quantitative DSC results shown in Fig. 3e further substantiate the GTV segmentation performance of MOSAIC compared with the teachers.

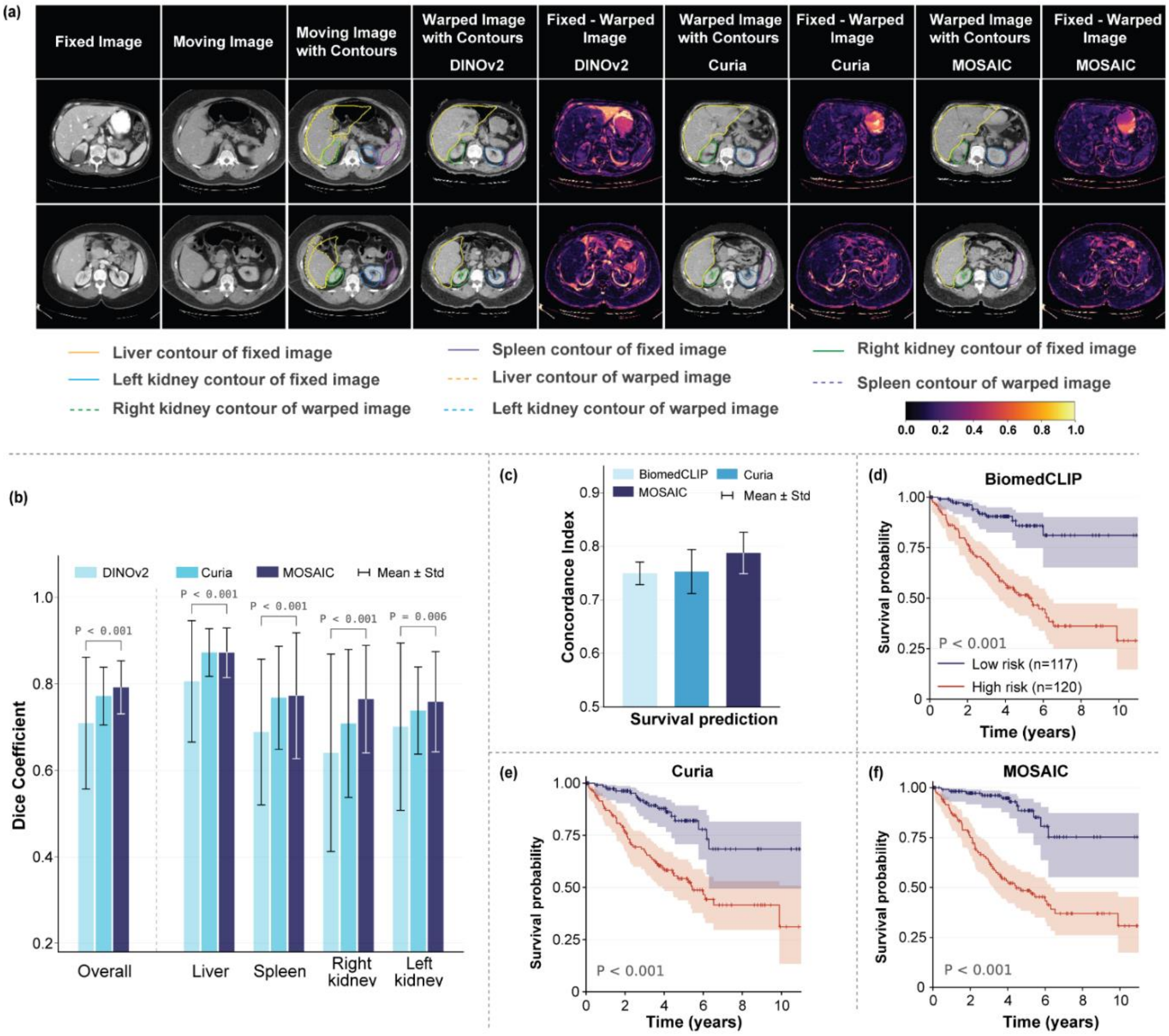

**Figure 4. MOSAIC supports intra-modality abdominal CT registration and survival prediction. a,** Representative AbdomenCT [38] registration results showing fixed images, moving images, moving−image contours, warped contours, and fixed−warped difference maps for DINOv2, Curia, and MOSAIC. Solid contours indicate fixed-image organ boundaries, and dashed contours indicate warped moving-image organ boundaries. **b,** Quantitative registration DSC performance on Abdomen CT across four abdominal organs: liver, spleen, right kidney, and left kidney. **c,** Survival prediction performance on the TCGA-KIRC [39] cohort reported using the C-index as mean ± standard deviation across five cross validation folds. **d-f,** Kaplan-Meier curves generated from pooled out-of-fold predictions for BiomedCLIP, Curia, and MOSAIC. High and low-risk groups were defined using the median risk score estimated from the corresponding training folds and the shaded regions indicate 95% CI.

### 2.4.3 Organ at risk segmentation

In pancreatic radiotherapy, accurate delineation of the OARs is intrinsic for reducing normal-tissue toxicity while preserving adequate tumor dose coverage. Thus To assess whether MOSAIC representations support this clinically demanding OAR segmentation setting, we evaluated MOSAIC on the pancreatic OAR benchmark [40], where OAR structures are thin, deformable and often poorly reconstructed on planning CT.

Across both OARs, MOSAIC achieved the best overall performance, with a mean DSC of 0.758 ± 0.033 (95% CI, 0.737-0.778) and an HD95 of 6.2 ± 0.7 mm (95% CI, 5.8-6.7 mm), outperforming both MedSAM (DSC: 0.742 ± 0.047; HD95: 6.3 ± 1.2 mm) and Curia (DSC: 0.715 ± 0.032; HD95: 7.4 ± 0.4 mm). This improvement was consistent across both structures: for the small bowel, MOSAIC achieved a DSC of 0.734 ± 0.077, compared with 0.709 ± 0.072 for MedSAM and 0.692 ± 0.087 for Curia; for the stomach/duodenum, MOSAIC achieved a DSC of 0.781 ± 0.086, compared with 0.775 ± 0.081 for MedSAM and 0.737 ± 0.098 for Curia. Per-class values are reported in Supplementary Table S7. Representative qualitative examples are presented in Fig. 3d, and the corresponding DSC summary is provided in Fig. 3f. As shown in Fig. 3d, MOSAIC-generated OAR contours more closely match the ground-truth annotations than those of the teacher FMs across representative axial slices. Collectively, these results indicate that multi-teacher distillation combines MedSAM's boundary-aware spatial cues with Curia's whole-body anatomical context, yielding a frozen encoder that supports dense delineation of thin and deformable OAR structures.

## 2.5 Registration

Registration provides a stringent probe of encoder feature quality, as it requires dense, spatially coherent feature maps that preserve geometry across patients. We evaluated MOSAIC on intra-modality AbdomenCT [38] registration task from Learn2Reg [41]. We compared MOSAIC against Curia and the baseline encoder DINOv2 [42] shown in Fig. 4a and Fig. 4b, with quantitative results summarized in Supplementary Table S8.

On AbdomenCT, MOSAIC achieved the highest average Dice score of 0.792 ± 0.061 across four abdominal organs (spleen, right kidney, left kidney, and liver), outperforming Curia (0.772 ± 0.067) and the baseline encoder (0.709 ± 0.152). MOSAIC also achieved the lowest overall HD95 of 7.8 ± 5.2 mm, compared with Curia (9.1 ± 6.0 mm) and the baseline encoder (12.4 ± 14.5 mm), demonstrating improved boundary alignment between the warped moving-label contours and the fixed-image labels. As shown qualitatively in Fig. 4a and quantitatively in Fig. 4b, MOSAIC provides stronger intra-modality abdominal CT registration than the baseline encoders. Collectively, these results substantiate that MOSAIC learns transferable anatomical representations that improve intra-modality abdominal CT registration.

## 2.6 Survival prediction

Beyond anatomical and pathological classification, survival prediction probes whether MOSAIC's representations carry prognostic information sufficient to stratify patient risk over time. We evaluated MOSAIC on the TCGA-KIRC [39] clear-cell renal carcinoma cohort using five-fold cross-validation in comparison with Curia, BiomedCLIP, and MedSAM. Quantitative results are summarized in Supplementary Table S9 and Fig. 4c, with Kaplan-Meier curves shown in Fig. 4d-f. MOSAIC achieved the highest concordance index (C-index) at 0.788 ± 0.039 across the five held-out folds (95% CI, 0.734-0.842), outperforming MedSAM (0.753 ± 0.041), BiomedCLIP (0.750 ± 0.021), and Curia (0.738 ± 0.044). Notably, on the 237-patient cohort, MOSAIC risk stratification was achieved without any survival-specific objective, deceased-status supervision, or time-to-event signal during pretraining, indicating that the distilled CT representation encodes prognostic information beyond classification or segmentation.

# 3. DISCUSSION

In this study, we introduce MOSAIC, a resolution-flexible multi-teacher self-supervised distillation framework for CT representation learning. By consolidating complementary knowledge from heterogeneous radiology FMs into a single ViT-based encoder, MOSAIC addresses a central limitation of current medical imaging FMs: the fragmentation of anatomical, semantic, spatial, and disease-relevant knowledge. Across downstream tasks: VQA, classification, segmentation, registration, and survival prediction, MOSAIC consistently matched or exceeded the performance of its teacher FMs, demonstrating that heterogeneous FM distillation can yield a unified CT encoder with broad representation capability.

A major contribution of this study is the demonstration that strong CT representations can be learned in a data-efficient manner using multiple heterogenous teachers. Utilizing ~1.5M 2D CT slices curated from six public datasets, a smaller corpus than those used by several large-scale radiology FMs, MOSAIC consolidated complementary teacher signals into a unified CT representation, improving performance across lesion-level classification, dense prediction, registration, and prognostic tasks. The representation-space analysis substantiates this conclusion, where MOSAIC achieved the strongest local anatomical organization in the UMAP analysis and retained substantial CKA similarity to all three teachers, with the highest alignment to Curia followed by BiomedCLIP and MedSAM. This pattern suggests that MOSAIC does not simply reproduce a single teacher representation. Instead, it consolidates complementary CT anatomical structure, semantic image-text knowledge, and boundary-aware spatial cues within a single embedding space.

The downstream evaluations further show that MOSAIC supports multiple levels of CT interpretation. In VQA, MOSAIC improved both closed-form and open-ended question answering, suggesting that the distilled encoder retains semantic information relevant to anatomical and pathological reasoning. In classification, MOSAIC matched the strongest teacher on CT organ recognition and achieved the best performance on tumor localization, renal lesion classification, and 3D pulmonary nodule classification. These results indicate that MOSAIC supports both global anatomical recognition and fine-grained lesion-level discrimination. Notably, the improvement on 3D pulmonary nodule classification demonstrates that features learned from 2D CT slices remain informative when aggregated for volume-level lesion characterization, suggesting that MOSAIC captures representations beyond isolated slice-level predictions.

MOSAIC also demonstrated consistent performance improvement in dense prediction tasks, where spatial coherence and boundary information are essential. In multi-organ abdominal segmentation, MOSAIC achieved the best overall DSC and lowest HD95, with strong performance for anatomically variable structures such as the pancreas and stomach. In lung GTV segmentation and pancreatic OAR segmentation, MOSAIC improved or matched teacher performance across clinically relevant targets, including nodal GTVs and thin, deformable OAR structures. These findings suggest that MOSAIC preserves boundary-aware information from segmentation-oriented supervision while enriching it with broader anatomical, pathology-relevant, and semantic context from the other teacher models.

Beyond classification and segmentation, MOSAIC improved intra-modality abdominal CT registration and kidney cancer survival prediction, demonstrating transfer to tasks with distinct computational and clinical requirements. Registration requires dense features that preserve anatomical correspondence across patients, whereas survival prediction requires patient-level representations associated with disease prognosis. The ability of MOSAIC to support both registration and survival prediction suggests that the distilled representation encodes not only local image appearance, but also higher-order anatomical and disease-relevant structure. Importantly, survival prediction performance was achieved without survival-specific pretraining or time-to-event supervision during representation learning, indicating that prognostic information can emerge from general CT representation learning when heterogeneous teacher signals are effectively integrated.

In the MOSAIC framework, this broad transferability was achieved in a single ViT encoder by using teacher-specific feature translators and multi-resolution training. The translators allow MOSAIC to learn from heterogeneous teachers without requiring shared architectures, identical feature dimensions, or matching spatial resolutions. Runtime positional-embedding interpolation and resolution-flexible translators enable the same backbone to operate across multiple input resolutions, supporting both global recognition tasks and fine-grained spatial tasks. Notably, MOSAIC showed consistent resolution-dependent performance gains across classification benchmarks, as shown in supplementary Fig. S1, suggesting that the model can exploit higher-resolution CT inputs when finer anatomical or lesion-level detail is available. The I-JEPA objective additionally provides a target-domain self-supervised signal directly from CT data, encouraging contextual learning beyond teacher-derived supervision. Collectively, these components provide a practical framework for building CT encoders that are both resolution-flexible and broadly transferable. Despite these advantages, this study has several limitations. First, MOSAIC was pretrained on 2D axial CT slices. Although volumetric information was incorporated during downstream aggregation for 3D classification and survival prediction, native 3D or hybrid 2D-3D pretraining may better capture inter-slice anatomical continuity and volumetric disease patterns. Second, the selection of teachers and the weighting of individual loss components may influence which representational properties are preferentially consolidated. Although the current teacher ensemble was designed to span complementary semantic, boundary-aware, and anatomy- and pathology-relevant representations, alternative teacher combinations or adaptive loss-weighting strategies may yield a different balance of capabilities. Consistent with the teacher-selection principle used in AM-RADIO [19], teacher models should therefore be selected based on the complementarity of their pretraining objectives, representational properties, and downstream capabilities rather than solely on their individual benchmark performance.

In conclusion, MOSAIC demonstrates that heterogeneous FM distillation, coupled with target-domain self-supervised predictive learning, can produce a transferable CT representation from a limited public pretraining corpus. By integrating semantic, spatial, anatomical, and disease-relevant knowledge into a single resolution-flexible encoder, MOSAIC can support diverse CT downstream tasks spanning visual reasoning, classification, segmentation, registration, and prognosis. These findings suggest that agglomerative distillation is a promising strategy for developing generalist medical imaging FMs that are data-efficient, scalable, and broadly applicable across clinically relevant CT tasks.

# 4. METHODS

The proposed MOSAIC framework aims to distill complementary knowledge from heterogeneous radiology FM teachers via teacher-specific feature translators coupled with a self-supervised I-JEPA objective on CT data enabling a single resolution-flexible ViT-based CT encoder transferable across diverse downstream tasks.

## 4.1 Distillation data curation

For pretraining, we curated a 2D CT image corpus comprising ~1.5 million axial slices aggregated from six public datasets: TotalSegmentator [33], ULS23 [43], SegRap [44], AbdomenAtlas [45], AbdomenCT-1K [46], and OPC-Radiomics [47] (Fig. 1b). Together, these datasets provide broad anatomical coverage and the heterogeneity required for effective multi-teacher distillation. All source 3D volumes were resampled to an in-plane voxel spacing of 0.45 x 0.45 mm to standardize physical scale across acquisitions. Because MOSAIC was pretrained across multiple input-resolution stages, slices were resampled during pretraining to the resolution required by each stage.

## 4.2 Multi-teacher distillation framework

### 4.2.1 Student backbone

The student backbone is the ViT-B encoder $f_\theta$ parametrized by trainable weights $\theta$, with 12 transformer layers, 12 attention heads, a hidden dimension of 768, and a patch size of 16, yielding ~86M trainable parameters. To process grayscale CT images, each single channel axial slices are replicated across three input channels. For an input CT slice of resolution $R \times R$, $R \in \{256, 512, 1024\}$, the encoder receives a tensor of $x \in \mathbb{R}^{(3 \times R \times R)}$ and produces $N = \left(\frac{R}{16}\right)^2$ spatial tokens along with a $[\text{CLS}]$ token. During pretraining, the spatial tokens define the feature representation $z = f_\theta(x) \in \mathbb{R}^{(N \times 768)}$ that is distilled against the teachers through teacher-specific translators. To enable multi-resolution training, positional embeddings are bicubically interpolated at runtime, avoiding the introduction of resolution-conditional parameters.

### 4.2.2 Ensemble of teachers

We adopt three radiology FMs, each selected based on their pretraining objective and complementary CT representation knowledge. Motivated by the agglomerative distillation strategy of AM-RADIO, which consolidates heterogeneous teacher models with distinct capabilities into a unified student backbone, our teacher ensemble spans semantic (BiomedCLIP), boundary-aware (MedSAM), and anatomy/pathology-aware (Curia) representation learning.

We denote each teacher’s frozen vision encoder as $T_i$ with frozen parameters $\Phi_i$ , and its output feature map as $h_i(x) \in \mathbb{R}^{(C_i \times H_i \times W_i)}, i \in \{1,2,3\}$, where $C_i$, $H_i$ and $W_i$ represents the teacher specific channel and spatial dimensions. BiomedCLIP [10], a vision-language FM pretrained by contrastively aligning biomedical image-text pairs on the PMC-15M corpus, is utilized as the first teacher $T_1$ to extract text-grounded semantic features $h_1 \in \mathbb{R}^{(768 \times 14 \times 14)}$ . To provide boundary-aware features $h_2 \in \mathbb{R}^{(256 \times 64 \times 64)}$, we use the image encoder of MedSAM [48], a medical adaptation of SAM pretrained on ~1.6M medical image-mask pairs, is utilized as the second teacher $T_2$. Finally, we use encoder of Curia [16], a self-supervised radiology FM pretrained on ~200M CT slices with the DINOv2 objective, as the third teacher $T_3$ to generate anatomy and pathology relevant feature map $h_3 \in \mathbb{R}^{(768 \times 32 \times 32)}$.

Collectively, these teachers span contrastive vision-language, supervised segmentation, and self-supervised in-domain pretraining at three spatial granularities. During pretraining, the teachers are frozen and only the student backbone and per-teacher translators are optimized.

### 4.2.3 Feature translators

As the latent space of each teacher differs (section 4.2.2), the student representations cannot be matched directly to teacher representations. Furthermore, the spatial dimension of the student encoders varies with input resolution during training. Thus, to bridge the latent features, we used lightweight adaptive feature translators. Specifically, each teacher-specific feature translators $g_i$ parameterized by trainable parameters $\Psi_i$ transform the student representations $z$ and maps it to a feature map $g_i(z;\ \Psi_i)\ \in \mathbb{R}^{(C_i \times H_i \times W_i)}, i\ \in \{1,2,3\}$ , that are aligned with the respective teacher feature $h_i$. The translators are shallow multi-resolution convolution blocks composed of two $(3 \times 3)$ convolution operators interleaved with LayerNorms followed by a final linear projection layer to match the channel dimension $C_i$. To adapt varying spatial granularities of the student features, LayerNorm is applied per token across the channel dimension, followed by a bilinear resampling that projects the student grid $\left(\frac{R}{16} \times \frac{R}{16}\right)$ to teacher grid $(H_i \times W_i)$, before the final projection, so that same translator can be used across training resolutions $R \in \ \{256, 512, 1024\}$.

## 4.3 Training objective

The MOSAIC pretraining objective multi-teacher feature distillation loss $\mathcal{L}_{distill}$ coupled with a self-supervised I-JEPA loss $\mathcal{L}_{JEPA}$ computed directly on the CT slices. The training objective $\mathcal{L}_{total}$ is defined as:

$$\mathcal{L}_{total}(x;\ \theta, \Psi, \varphi) = (1 - \lambda).\mathcal{L}_{distill}(x;\ \theta, \Psi) + \lambda.\mathcal{L}_{JEPA}(x;\ \theta, \varphi) \tag{1}$$

Where $\Psi = \{\Psi_i\}$ denotes the translator parameters, $\varphi$ denotes the I-JEPA predictor parameters, and weight factor $\lambda$ is set to 0.5.

### 4.3.1 Multi-teacher distillation loss

Inspired by AM-RADIO [19]and Theia [20], we adopt agglomerative cosine and smooth-L1 loss for multi-teacher distillation loss. To accommodate different scales of teacher representations, each teacher feature maps $h_i$ was first standardized per channel using mean $\mu_i \in \mathbb{R}^{(C_i)}$ and standard deviation $\sigma_i \in \mathbb{R}^{(C_i)}$ estimate on a held-out subset of the pretraining corpus.

$$\hat{h}_i(x) = \frac{(h_i(x) - \mu_i(x))}{(\sigma_i)} \tag{2}$$

After per-teacher normalization, each translator output $g_i(f_\theta(x);\ \Psi_i)$ was matched against the standardized teacher map $\hat{h}_i(x)$ using a convex combination of cosine term $\mathcal{L}_{cos}$ and smooth-L1 term $\mathcal{L}_{SL1}$ applied per teacher and averaged with uniform weights. The multi-teacher distillation loss $\mathcal{L}_{distill}$ is constructed as:

$$\mathcal{L}_{distill}(x;\ \theta, \Psi) = \sum_{i}^{M} \alpha_i \left[ \beta.\mathcal{L}_{cos}\left(g_i(f_\theta(x);\ \Psi_i), \hat{h}_i(x)\right) + (1 - \beta).\mathcal{L}_{SL1}\left(g_i(f_\theta(x);\ \Psi_i), \hat{h}_i(x)\right) \right] \tag{3}$$

Where $\alpha_i$ is the loss weight set for each teacher ($\alpha_i = \frac{1}{M}$) and $\beta$ is the weight for balancing the cosine and smooth-L1 loss.

### 4.3.2 Self-supervised I-JEPA loss

To encourage the student to learn data-grounded contextual representations beyond the union of the teacher manifolds, MOSAIC additionally optimizes a self-supervised I-JEPA based branch on top of the same student backbone $f_\theta$. The I-JEPA branch comprises an exponential-moving-average (EMA) target encoder $f_\xi$, whose parameters are updated as an EMA of $\theta$, and a small transformer predictor $p_\varphi$. For each input slice, we sample one context block and $K$ non-overlapping target blocks $(K \geq 1)$ from the $\left(\frac{R}{16}\right)^2$ student token grid. The predictor takes the students encoding of the context tokens and predicts the latent representation of each target block, supervised by smoot-L1 against the encoders representation of the corresponding target tokens. The self-supervised I-JEPA loss $\mathcal{L}_{JEPA}$ is constructed as:

$$\mathcal{L}_{JEPA}(x;\ \theta, \varphi) = \frac{1}{K} \sum_{1}^{K} \mathcal{L}_{SL1}(\hat{z}_k, z_k) \tag{4}$$

Where $\hat{z}_k = p_\varphi(f_\theta(x_{ctx}), m_k)$ is the predictor output for the $k$-th target block conditioned on the positional mask $m_k$ and $z_k = sg[f_\xi(x)]_{m_k}$ is the corresponding EMA encoder target with $sg[\cdot]$ denoting the stop-gradient operator. "All other parameters follow the I-JEPA defaults [26].

## 4.4 Training and implementation

We trained MOSAIC using the AdamW optimizer [49, 50] with cosine annealing learning rate scheduler [51], a batch size of 64 and learning rate of $1.5 \times 10^{-4}$. The teacher backbones (BiomedCLIP, MedSAM, and Curia) are frozen during the pretraining, and only the student parameters $\theta$, translator parameters $\psi$, and I-JEPA predictor parameters $\varphi$ are updated. Standardized feature maps $\hat{h}_i$ are precomputed once per slice per-training resolution, cached to disk and utilized as fixed targets during the training. We follow a three-stage training schedule: first in stage $S_1$ we pretrain at resolution $R = 256$ for 20 epochs to anchor the backbone in a low-compute regime; next, in stage $S_2$, we raise the resolution to $R = 512$ for 20 epochs inheriting the weights from stage $S_1$; Finally, in stage $S_3$, we train simultaneously at $R \in \{512, 1024\}$ for 20 epochs, sampling one resolution per batch. In particular, every slice in a batch is resized to the same sampled resolution, so all samples share an identical token count, and the batch propagates forward as a standard dense tensor. For the training, we utilized a NVIDIA RTX A6000 Pro GPU. After pretraining, the translators $g_i$, the I-JEPA predictor $p_\varphi$, and the EMA target encoder $f_\xi$ are discarded, only the student backbone $f_\theta$ and the distilled weights are utilized for downstream tasks.

## 4.5 Downstream Evaluation

To comprehensively assess the quality of distilled representations of the student encoder across the CT downstream tasks, we evaluated the student encoder on 10 tasks grouped under five groups: VQA, segmentation, classification, registration, and survival-prediction. For each downstream task, we trained task-specific heads, and the student encoder remains frozen unless otherwise specified. The following sections describe the adaptation strategy used for each task family.

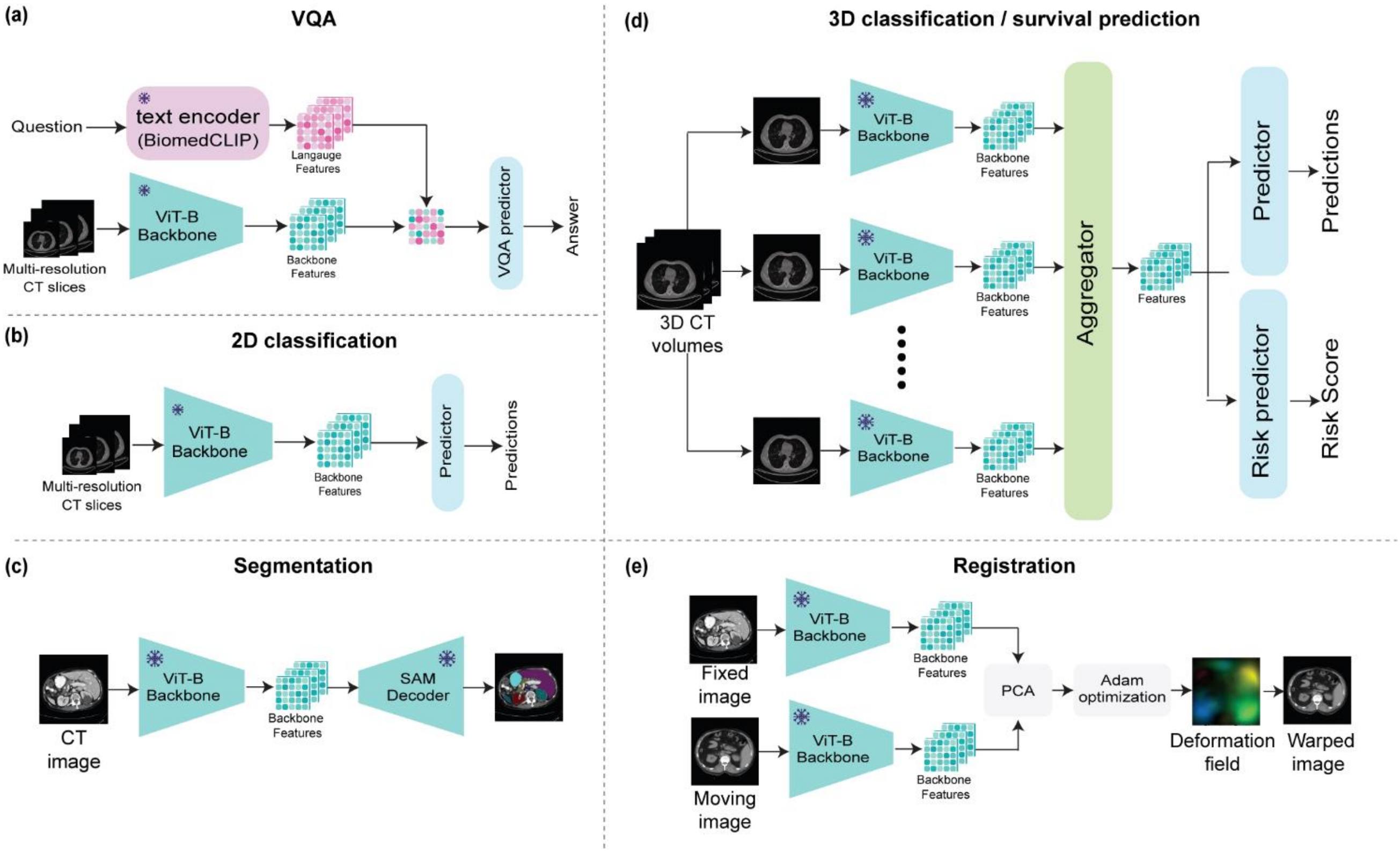

**Figure 5. Downstream evaluation pipelines.** **a,** VQA evaluation pipeline where CT slices are encoded by the frozen MOSAIC or teacher image encoder, fused with question embeddings from a frozen text encoder, and passed to a VQA predictor to generate an answer. **b,** 2D classification pipeline, where frozen encoder features are passed to a task-specific prediction head for image-level or lesion-level classification. **c,** Segmentation pipeline, where MOSAIC or teacher encoder features are coupled with a SAM-style decoder for mask prediction. **d,** Volume-level 3D classification and survival prediction pipeline, where per-slice features are aggregated before classification or Cox risk prediction. **e,** Registration evaluation pipeline where fixed and moving image features are reduced by PCA and used by an optimization-based registration solver to estimate a deformation field.

### 4.5.1 Visual question answering:

To evaluate whether the foundation model could answer questions about medical images, we performed a visual question answering (VQA) task, in which the model is given an image and a question written in natural language and must provide the correct answer. For VQA evaluation, we utilized the PubMedCLIP [52] framework, in which VQA is formulated as classification over a closed answer vocabulary. We replaced the image encoder with the student or teacher encoder being evaluated and used the frozen PubMedBERT-based text encoder from BiomedCLIP [10] as the text encoder. The framework was fine-tuned with a Question-Category-Recognition (QCR) auxiliary loss alongside the main cross-entropy loss using the Adam optimizer and a 10-value log-spaced learning-rate grid search. Metrics including the closed accuracy and open accuracy were used to evaluate the performance. Closed-question accuracy measures correct responses to predefined-answer questions, while open-question accuracy measures correct responses to questions with a broader range of possible answers.

### 4.5.2 Classification:

For classification evaluation, we trained the task-specific heads on top of the frozen student or teacher encoders being evaluated. For the classification heads, we considered three head designs, Classification from the class token: a linear layer was trained on top of the [CLS] token of the ViT, which is suitable for image-level tasks anchored by a single global representation. Classification from globally averaged patch tokens: the spatial tokens $z = f_{\theta}(x) \in \mathbb{R}^{(N \times 768)}$ were averaged across the $N$ patches, and a linear layer was trained on the pooled vector. Mask-aware pooling: for tasks where a ground truth segmentation mask of the target region was available, the spatial tokens belonging to the mask were average-pooled and classified linearly, providing a target conditioned summary of encoder features.

For each classification task, the best pooling and learning rate combination was selected using the validation set by grid search over the three pooling strategies and grid search of 10 learning rates on the validation split. For 3D volume classification, per-slice spatial tokens were first extracted for every axial slice of the volume and then aggregated through the three-slice attention module, which compresses the per-slice features into a single volume-level representation before the final linear head. All classification heads were trained by utilizing cross-entropy loss using the SGD optimizer. Metrics such as accuracy, balanced accuracy and AUROC were used for performance evaluation.

### 4.5.3 Segmentation:

Segmentation evaluates the ability of FM to generate pixel-level annotations of anatomical structures or pathological regions in CT images. For each segmentation task, the conventional SAM image encoder of SAM [53] was replaced with the student or teacher encoder, while retaining the prompt encoder and mask decoder from SAM. A lightweight projection head was attached on top of the encoder features to match the channel dimension expected by the SAM mask decoder. The projection head, prompt encoder, and mask decoder were fine-tuned jointly while the backbone remained frozen. The training objective followed MedSAM [48] by combining Dice loss with binary cross-entropy loss. Optimization was performed using AdamW for 6 epochs, and the best learning rate was selected by grid search on the held-out validation split. DSC and HD95 were used for performance evaluation.

### 4.5.4 Registration:

For registration evaluation, we utilized the training-free DINO-Reg [54] framework, where dense image features generated by a frozen encoder are aligned using a classical optimization-based registration solver. Specifically, spatial tokens were extracted from the final transformer layer of each frozen student/teacher encoder evaluated at an input resolution of $1024 \times 1024$ and reduced to 24 dimensions employing principal component analysis (PCA). The resulting dense feature maps encode anatomically meaningful correspondences between the volumes.

For deformable image registration, a rigid pre-alignment was first performed by selecting the best-matching slice pair between the moving and fixed volumes based on pairwise [CLS] token similarity. The deformable displacement field was then optimized using ConvexAdam [55], a two-stage solver that combines a discrete convex search for a coarse displacement field with continuous Adam-driven refinement of the dense field. The objective minimized a voxel-wise squared $L_2$ feature-space discrepancy between the warped moving feature volume and the fixed feature volume, with a smoothness penalty on the displacement gradient added to suppress folded or non-physical deformations. The solver iterates 1000 times per image pair on the prepared features, and no gradients flow back to the encoder. Registration performance was evaluated using the metrics DSC and HD95.

### 4.5.5 Survival prediction:

Survival prediction evaluates the ability of FMs to stratify patient risk (Fig. 5d). For the survival prediction evaluation, per-slice [CLS] tokens from the frozen student or teacher encoder were mean-pooled across the axial slices of a CT volume to obtain a patient-level feature vector. A linear Cox proportional-hazards regression head was trained using the Cox negative partial log-likelihood, as implemented in torchsurv [56]. The cohort was evaluated using five-fold cross-validation: in each iteration, the Cox head was trained on four folds and evaluated on the held-out fold. Harrell's C-index [57] was computed from the continuous held-out risk scores. For Kaplan-Meier visualization, each held-out patient was assigned to the high or low-risk group using the median risk score estimated from the corresponding training folds, preventing information leakage. Out-of-fold group assignments were then pooled to generate the Kaplan-Meier curves, and groups were compared using a two-sided log-rank test.

### 4.5.6 Evaluation metrics

As discussed in Sections 4.5.1-4.5.5, accuracy, balanced accuracy, AUROC, DSC, HD95, and C-index were used as evaluation metrics to assess MOSAIC performance across the five downstream task families.

**Accuracy:** Accuracy reflects the proportion of correct predictions over the total number of predictions and is defined as:

$$Accuracy = \frac{TP + TN}{TP + TN + FP + FN} \tag{5}$$

**Balanced accuracy:** Balanced accuracy quantifies classification performance when the class distribution is imbalanced. It is defined as the mean per-class recall and was used for classification tasks in which conventional accuracy could overstate performance by favoring the majority class. The balanced accuracy is defined as:

$$Balanced\ accuracy = \frac{1}{|C|} \sum_{c \in C} \frac{TP_c}{TP_c + FN_c} \tag{6}$$

Where C is the set of classes, $TP_c$ is the number of true positives for class $c$ and $FN_c$ is the number of false negatives for class $c$.

**AUROC:** AUROC measures the ability to distinguish between positive and negative classes across classification thresholds. It is computed as the area under the ROC curve by plotting the true positive rate $(TPR)$ and false positive rate $(FPR)$:

$$AUROC = \int\limits_0^1 TPR(FPR)\ d(FPR) \tag{7}$$

Where $TPR = \frac{TP}{TP+FN}$, and $FPR = \frac{FP}{FP+TN}$

**Dice similarity coefficient:** DSC measures the overlap between the predicted mask and corresponding ground-truth mask. It is the standard metric used for the evaluation of medical image segmentation and registration. It is defined as:

$$DSC(A.B) = \frac{2|A \cap B|}{|A| + |B|} \tag{8}$$

Where A represents the predicted mask and B represents the ground-truth mask.

**95$^{th}$-percentile Hausdorff distance:** HD95 measures boundary disagreement between a predicted mask and the ground-truth mask while reducing sensitivity to extreme outliers. HD95 is defined as:

$$HD95(A,B) = max\{P_{95}(\{d(a, \partial B): a \in \partial A\}, P_{95}\ (\{d(a, \partial A): b \in \partial B\}))\} \tag{9}$$

Where $\partial A$ and $\partial B$ denote the boundary surfaces of masks A and B, $d(\cdot,\cdot)$ denote Euclidean distance, and $P_{95}$ denotes the 95$^{th}$ percentile of the distance distribution.

**Concordance index:** C-index evaluates the ability of a survival model to correctly rank patients according to risk. It is defined as the proportion of comparable patient pairs for which the predicted risk scores agree with the observed survival ordering. C-index is defined as:

$$C-index = \frac{1}{|P|} \sum_{(i,j) \in P} \nVdash (\hat{t}_i < \hat{t}_j), \tag{10}$$

Where $P$ represents set of comparable pairs in which patient $i$ experienced the event before patient $j$. The predicted risk scores or survival times are denoted by $\hat{t}_i$, $\hat{t}_j$ and $I(\cdot)$ is an indicator function that equals 1, when the predicted ordering agrees with the observed ordering. A C-index of 1 indicates perfect concordance, whereas a value of 0.5 corresponds to random prediction.

**Statistical analysis:** All reported metrics were accompanied by $95\%$ CI estimated using non-parametric percentile bootstrap resampling with $B = 1000$ resamples. Resampling was performed at per-image level for image-based tasks and per-patient level for survival prediction, which was evaluated using five-fold cross-validation. For each bootstrap replicate, the fold-level C-indices were averaged across five folds. Statistical significance between MOSAIC and each baseline was assessed using a two-sided paired bootstrap test on the per-task difference in the primary metric, with the null hypothesis that the metric difference was zero.

## 5. DATA AND CODE AVAILABILITY

Data, source, code, pretrained model weights, and evaluation scripts will be made available upon publication.

## 6. FUNDING

This work was supported in part by the National Institutes of Health/National Cancer Institute under grant R01CA272991 and by the National Institutes of Health/National Institute of Biomedical Imaging and Bioengineering under grant R01EB032680.

## 7. AUTHOR CONTRIBUTIONS

X.Y. conceived the study. P.R. developed the methodology, implemented the framework, performed the experiments and analyses, and prepared the initial manuscript and figures. M.H., S.W., K.D.S., H.A., Z.T., C.C., and J.Z. contributed to methodology, validation, clinical, and technical interpretation. X.Y. supervised the study and provided project administration.